\documentclass{article}
\pdfoutput=1

\PassOptionsToPackage{square,comma}{natbib}

\usepackage[dblblindworkshop, final]{neurips_2026}
\workshoptitle{SLMs for Agentic Systems (SLM-Agents)}

\usepackage[utf8]{inputenc}
\usepackage[T1]{fontenc}
\usepackage{hyperref}
\usepackage{url}
\usepackage{booktabs}
\usepackage{amsfonts}
\usepackage{amsmath}
\usepackage{amssymb}
\usepackage{nicefrac}
\usepackage{microtype}
\usepackage{xcolor}
\usepackage{graphicx}
\usepackage{subcaption}
\usepackage{placeins}%

\newcommand{\pepite}{PéPITE}

\title{\pepite: Position-Preserving Image Token Exclusion\\for Efficient GUI Grounding}

\author{%
  Avshalom Manevich \quad Emrick Sinitambirivoutin\\
  \textnormal{H Company} \\
  \textnormal{\texttt{\{avshalom.manevich, emrick.birivoutin\}@hcompany.ai}}
}

\begin{document}

\maketitle

\begin{abstract}
GUI-grounding models, which map a natural-language instruction and a screenshot to a click position, are core to computer-use agents, and image tokens account for most of their serving cost: prefill compute, KV-cache memory, and image-embedding-cache capacity. We introduce Position-Preserving Image Token Exclusion (\pepite), a training-free method that scores each image token's redundancy by mean pairwise cosine similarity of the vision-encoder embeddings and drops the most redundant fraction $\rho$. Most token-reduction methods merge tokens or renumber the remaining tokens, which discards the spatial identity that localization depends on; concurrent GUI-specific methods keep positions but select tokens from pixel statistics or with a trained scorer conditioned on the instruction, which prevents caching. \pepite{} leaves each remaining token at its original 2D position and scores the image alone, so a pruned image is encoded once and reused across requests. We evaluate seven open-source grounding models on ScreenSpot-v2 and ScreenSpot-Pro against random pruning at the same token budget and downscaling. At $\rho=0.5$, five of the models lose a median of 1.2 points on ScreenSpot-v2 and 3.0 on ScreenSpot-Pro, while the other two degrade severely; we analyze their errors and propose an explanation for each. In a simulated agent workload, serving throughput rises by a mean of 29\% without vLLM's embedding cache and 44\% with it. The savings in KV-cache and embedding-cache memory matter most on the consumer and edge hardware where 3B--9B grounding models run locally. Mechanistic analyses of the hybrid-attention Qwen3.5 architecture offer a possible explanation for why the score selects well: the model's recurrent update gates already down-weight high-redundancy tokens, and pruning does not reduce the attention mass on the grounding target. We release a vLLM implementation and the experiment code.
\end{abstract}

\section{Introduction}
\label{sec:intro}

At each step of a trajectory, a computer-use agent's GUI-grounding model receives a natural-language instruction and a screenshot and predicts the pixel coordinates of the next click \citep{cheng2024seeclick,qin2025uitars}. Image tokens dominate these prompts: a desktop screenshot occupies thousands of tokens, the instruction a few dozen. The vision context therefore determines prefill compute, KV-cache size, and the capacity of the image-embedding cache that serving engines use to avoid re-encoding a recurring image \citep{kwon2023vllm}.

Screenshots contain large uniform regions, so many of their tokens are redundant. Localization, however, depends on where each token sits, and pruning can damage the spatial information grounding needs \citep{endo2025feather,huang2026nuwa,sun2026ivcprune}. \pepite{} drops tokens before the language model runs, leaves each remaining token at its original 2D position, and scores the image independently of the instruction, so a pruned image is encoded once and cached; at ratio $\rho$, the embedding cache holds $1/(1-\rho)$ times as many images.

\begin{figure}[t]
  \centering
  \begin{subfigure}[t]{0.495\linewidth}
    \includegraphics[width=\linewidth]{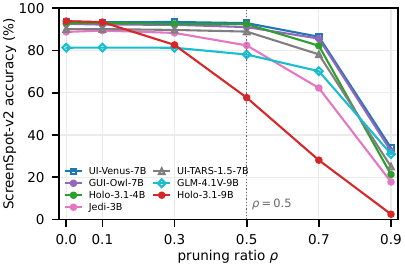}
    \caption{ScreenSpot-v2 accuracy against the pruning ratio $\rho$.}
    \label{fig:accuracy}
  \end{subfigure}\hfill
  \begin{subfigure}[t]{0.495\linewidth}
    \includegraphics[width=\linewidth]{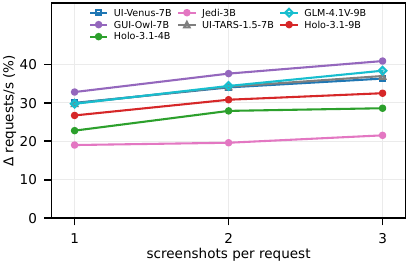}
    \caption{Requests served per second at $\rho{=}0.5$, relative to the unpruned model (protocol in Appendix~\ref{app:impl}).}
    \label{fig:throughput}
  \end{subfigure}
  \caption{Grounding accuracy (a) and serving throughput (b) under \pepite.}
  \label{fig:main}
\end{figure}

Our contributions are: (i) a redundancy score computed on the vision-encoder output and independent of the instruction, which leaves each remaining token at its original 2D position, so pruned images can be cached; (ii) a vLLM implementation for the three model families we evaluate that caches the pruned embeddings with their sparse positions and, in a simulated agent workload, raises serving throughput by a mean of 29\% without vLLM's embedding cache and 44\% with it; (iii) an evaluation of seven grounding models against random-pruning and downscaling baselines, in which five tolerate half the image tokens and two do not, and, on the two Holo-3.1 models, a comparison with a diversity-based selector (DivPrune); and (iv) an error analysis of the two failures, including a directed-pruning experiment consistent with a token-counting explanation for Holo-3.1-9B, and a renumbering ablation showing that the original positions are essential.

\section{Methodology}
\label{sec:method}

\paragraph{Token exclusion.}
Let $e_1, \dots, e_N$ be the vision-encoder output embeddings of one image. We score each token's redundancy as its mean cosine similarity to the rest of the image,
\begin{equation}
  r_i = \frac{1}{N-1} \sum_{j \neq i} \frac{e_i^\top e_j}{\|e_i\|\,\|e_j\|},
  \label{eq:score}
\end{equation}
and exclude the $\lceil \rho N \rceil$ highest-scoring tokens; the ratio $\rho$ is the method's only hyperparameter. Following the literature, we call this pruning. The remaining tokens keep their original 2D M-RoPE grid coordinates $(t, h, w)$ \citep{wang2024qwen2vl}; since M-RoPE advances the position of the text after an image by the image's grid size rather than its token count, that text keeps its positions. Keeping these coordinates is essential (\S\ref{sec:results}).

The score in Eq.~\ref{eq:score} does not depend on the instruction, unlike instruction-conditioned criteria \citep{chen2024fastv,zhang2025sparsevlm,ouyang2026focusui}, whose selection must be recomputed for every request and cannot be cached. Methods that reduce tokens directly from the screenshot's pixels \citep{li2026aquaui,wang2026pixelprune} also ignore the instruction. \pepite{} instead prunes after the vision encoder, so the encoder sees the whole screenshot and redundancy is scored on the features the language model receives; in exchange, the encoder saves no compute.

\paragraph{Serving integration.}
We implement \pepite{} in vLLM \citep{kwon2023vllm}, alongside its existing video pruning \citep{bagrov2025evs}: scoring runs once per image at encode time, the processor emits one placeholder per kept token, and the kept tokens' positions are cached with their embeddings.

\section{Experiments}
\label{sec:experiments}

\paragraph{Models.}
We evaluate seven open-source grounding models (3B--9B): Holo-3.1-4B/9B \citep{hcompany2026holo31}, UI-Venus-7B \citep{gu2025uivenus}, GUI-Owl-7B \citep{ye2025mobileagentv3}, Jedi-3B \citep{xie2025jedi}, UI-TARS-1.5-7B \citep{qin2025uitars}, and GLM-4.1V-9B \citep{glm2025glm41v}.

\paragraph{Benchmarks and protocol.}
Unless stated otherwise, we prune at $\rho{=}0.5$.

\textit{Efficiency:} we send 256 grounding requests at concurrency 64, each with one to three screenshots and a 128-token output, with and without pruning on the same vLLM build. Every screenshot is unique, so no cache can reuse work and the measured gain comes from pruning alone. A simulated agent workload then sends the last three screenshots at each step, with and without vLLM's embedding cache, to measure the gain when screenshots recur (Appendix~\ref{app:impl}).

\textit{Accuracy:} ScreenSpot-v2 \citep{wu2025osatlas} (1{,}271 items; mobile, desktop and web) and ScreenSpot-Pro \citep{li2025screenspotpro} (1{,}581; high-resolution professional apps with small targets), with greedy decoding and each model's grounding prompt (Appendix~\ref{app:impl}); a click inside the target box is correct. We also sweep $\rho$ from 0.1 to 0.9 on ScreenSpot-v2 to find where accuracy starts to fall.

\textit{Baselines:} random selection and DivPrune's diversity selection \citep{alvar2025divprune}, with \pepite's token budget and original positions, test whether the selection rule matters. Downscaling the screenshot by $1/\sqrt{2}$ per side tests whether selecting tokens beats sending a smaller image; it outperforms many token-reduction methods on general VQA \citep{liao2026rightbenchmark} and matches \pepite's budget for four of the seven models (Appendix~\ref{app:impl}).

\textit{Token positions:} to test whether the original 2D positions are necessary, we keep \pepite's selection and give the kept tokens either a single 1-D index, as for text, or consecutive column indices within each row. Applying each scheme without pruning separates its own cost from that of pruning.
DivPrune and the position experiments run on the Holo-3.1 models in Hugging Face transformers, which matches our vLLM integration within 0.7 points; all other experiments use vLLM (Appendix~\ref{app:impl}).

\begin{table}[t]
  \caption{Accuracy (\%) at $\rho{=}0.5$. 95\% confidence intervals: $\pm$1.3--2.7 (ScreenSpot-v2), $\pm$1.8--2.5 (ScreenSpot-Pro).}
  \label{tab:main}
  \centering
  \small
  \setlength{\tabcolsep}{3.8pt}
  \begin{tabular}{lrrrrrrrr}
    \toprule
    & \multicolumn{4}{c}{ScreenSpot-v2} & \multicolumn{4}{c}{ScreenSpot-Pro} \\
    \cmidrule(lr){2-5} \cmidrule(lr){6-9}
    Model & unpruned & \pepite & downscaled & random & unpruned & \pepite & downscaled & random \\
    \midrule
    UI-Venus-7B            & 93.7 & 92.9 & 94.3 & 87.7 & 50.2 & 42.0 & 46.8 & 29.4 \\
    GUI-Owl-7B             & 92.6 & 91.0 & 91.9 & 85.3 & 51.8 & 48.8 & 47.9 & 34.1 \\
    Holo-3.1-4B            & 92.8 & 92.5 & 91.3 & 72.4 & 66.2 & 65.3 & 59.0 & 24.1 \\
    Jedi-3B                & 88.8 & 82.4 & 89.1 & 65.8 & 36.3 & 20.3 & 36.7 & 21.8 \\
    Holo-3.1-9B            & 93.9 & 57.7 & 92.9 & 53.0 & 69.5 & 21.4 & 61.8 & 15.1 \\
    UI-TARS-1.5-7B         & 90.1 & 88.9 & 89.4 & 78.6 & 44.0 & 40.2 & 39.3 & 22.7 \\
    GLM-4.1V-9B            & 81.3 & 78.0 & 79.9 & 74.5 & 25.5 & 24.4 & 22.1 & 15.7 \\
    \bottomrule
  \end{tabular}
  \vspace{-8pt}%
\end{table}

\section{Results and discussion}
\label{sec:results}

\paragraph{Efficiency.}
At $\rho{=}0.5$, pruning halves the image tokens and their KV-cache entries; it shortens the language-model prefill but not preprocessing or the vision encoder. With one screenshot per request, the seven models serve 19--33\% more requests per second, and 22--41\% more with three (Figure~\ref{fig:throughput}; Table~\ref{tab:serving} in Appendix~\ref{app:impl}). Because the score ignores the instruction, pruned images can also be stored in vLLM's embedding cache. In the simulated agent workload, \pepite{} gains 19--33\% without that cache and 33--50\% with it, and pruning and the cache together reach 1.9--2.1$\times$ the throughput of using neither (Table~\ref{tab:agentgain}).

\begin{table}[b]
  \begin{minipage}[t]{0.41\linewidth}
    \caption{Throughput gain in the simulated agent workload.}
    \label{tab:agentgain}
    \centering
    \footnotesize
    \setlength{\tabcolsep}{4pt}
    \begin{tabular}{lrrr}
      \toprule
      Model & no cache & cache & both \\
      \midrule
      Holo-3.1-4B    & +27\% & +38\% & +91\% \\
      Holo-3.1-9B    & +27\% & +42\% & +90\% \\
      UI-Venus-7B    & +30\% & +47\% & +102\% \\
      GUI-Owl-7B     & +33\% & +50\% & +101\% \\
      Jedi-3B        & +19\% & +33\% & +104\% \\
      UI-TARS-1.5-7B & +31\% & +48\% & +103\% \\
      GLM-4.1V-9B    & +33\% & +49\% & +109\% \\
      \bottomrule
    \end{tabular}
  \end{minipage}\hfill
  \begin{minipage}[t]{0.565\linewidth}
    \caption{Accuracy (\%) of Holo-3.1 by selection rule, $\rho{=}0.5$.}
    \label{tab:selection}
    \centering
    \footnotesize
    \setlength{\tabcolsep}{3pt}
    \begin{tabular}{llrrrr}
      \toprule
      Model & Benchmark & unpruned & \pepite & random & DivPrune \\
      \midrule
      4B & ScreenSpot-v2  & 92.7 & 92.6 & 73.1 & 60.2 \\
         & ScreenSpot-Pro & 66.0 & 64.9 & 23.5 & 14.0 \\
      9B & ScreenSpot-v2  & 93.9 & 57.8 & 52.8 & 39.7 \\
         & ScreenSpot-Pro & 69.4 & 20.8 & 14.7 & 16.4 \\
      \bottomrule
    \end{tabular}
  \end{minipage}
\end{table}

\paragraph{Accuracy.}
Most models lose little accuracy under pruning (Figure~\ref{fig:accuracy}, Table~\ref{tab:main}): at $\rho{=}0.3$, six are within 2 points of their unpruned accuracy, and accuracy drops sharply only past $\rho{=}0.5$. At $\rho{=}0.5$, five of the seven models lose at most 3.2 points on ScreenSpot-v2 and 8.2 on ScreenSpot-Pro. Two do not tolerate pruning: Holo-3.1-9B degrades severely (ScreenSpot-v2: $93.9 \to 57.7$) and Jedi-3B drops 16.0 points on ScreenSpot-Pro; the error analysis below separates the two failure modes.

\paragraph{Comparison with baselines.}
Random pruning loses more accuracy than \pepite{} in 13 of 14 comparisons, often far more (Holo-3.1-4B on ScreenSpot-v2: $-20.4$ points versus $-0.3$; Table~\ref{tab:main}). The exception, Jedi-3B on ScreenSpot-Pro (21.8 vs.\ 20.3), follows from its input downscaling (see the error analysis). DivPrune does worse than random in three of four comparisons (Table~\ref{tab:selection}): it keeps one token per cluster of similar tokens and so discards repeated text and icons. Downscaling is a stronger baseline. On ScreenSpot-v2, excluding Holo-3.1-9B, the median loss is 0.7 points under downscaling and 1.4 under \pepite. On ScreenSpot-Pro, \pepite{} beats downscaling for every tolerant model whose downscaled input has the same number of tokens (Holo-3.1-4B $+6.3$, GUI-Owl-7B and UI-TARS-1.5-7B $+0.9$), and also for GLM-4.1V-9B ($+2.3$), whose downscaled inputs keep $1.3\times$ more tokens. Downscaling wins for UI-Venus-7B, whose downscaled inputs keep $1.4\times$ more tokens, and for the two failing models (Jedi-3B's downscaled inputs keep $1.9\times$ more; Appendix~\ref{app:impl}). \pepite{} is thus most useful on high-resolution screens, where downscaling lowers the resolution of every element.

\begin{table}[t]
  \begin{minipage}[t]{0.405\linewidth}
    \caption{ScreenSpot-v2 accuracy (\%) of Holo-3.1 by position scheme, $\rho{=}0.5$.}
    \label{tab:renum}
    \centering
    \footnotesize
    \setlength{\tabcolsep}{4pt}
    \begin{tabular}{lrr}
      \toprule
      Positions & 4B & 9B \\
      \midrule
      original, no pruning & 92.7 & 93.9 \\
      1-D, no pruning      & 54.7 & 62.3 \\
      original (\pepite)        & 92.6 & 57.8 \\
      compacted columns         & 39.2 & 36.1 \\
      1-D                       & 53.2 & 27.8 \\
      \bottomrule
    \end{tabular}
  \end{minipage}\hfill
  \begin{minipage}[t]{0.555\linewidth}
    \caption{Mean signed click error on ScreenSpot-Pro (\% of screen size), $\rho{=}0.5$; unpruned in parentheses.}
    \label{tab:direction}
    \centering
    \footnotesize
    \setlength{\tabcolsep}{4pt}
    \begin{tabular}{lrrr}
      \toprule
      Model & $\Delta x$, left half & $\Delta x$, right half & $\Delta y$ \\
      \midrule
      Holo-3.1-4B  & $+2.7$ ($+3.2$) & $-3.7$ ($-3.5$) & $-0.3$ ($+0.2$) \\
      Jedi-3B      & $+7.7$ ($+4.5$) & $-3.6$ ($-4.0$) & $+0.3$ ($-0.6$) \\
      Holo-3.1-9B  & $-2.1$ ($+3.9$) & $-20.8$ ($-3.7$) & $-0.8$ ($-0.4$) \\
      Qwen3.5-9B  & $-3.7$ ($+1.8$) & $-18.2$ ($+0.9$) & $-2.3$ ($-1.9$) \\
      \midrule
      \multicolumn{4}{l}{\textit{compacted columns}} \\
      Holo-3.1-4B  & $-6.1$ ($+3.1$) & $-32.6$ ($-3.5$) & $-0.1$ ($+0.2$) \\
      \bottomrule
    \end{tabular}
  \end{minipage}
\end{table}

\paragraph{Token positions.}
Table~\ref{tab:renum} tests whether the original positions are necessary. A single 1-D index, as for text, costs Holo-3.1-4B 38 points even without pruning because it discards the 2D layout, so it cannot isolate the effect of pruning. Compacting the columns within each row can: without pruning it changes no position, and after pruning it moves each row's kept tokens left onto consecutive columns. A model that reads positions should then click left of its target, and Holo-3.1-4B does: it drops from 92.6 to 39.2 on ScreenSpot-v2, and on ScreenSpot-Pro its right-half clicks land 33\% of the width to the left with no vertical error (Table~\ref{tab:direction}), so the 4B depends on the original positions. Holo-3.1-9B drifts the same way under \pepite{} without any renumbering, which suggests that it partly counts the kept tokens (see below).

\paragraph{Error analysis.}
The two models that do not tolerate pruning fail in different ways. Table~\ref{tab:direction} reports the mean signed click error: $\Delta x$ is the predicted minus the true horizontal position, averaged over targets in each screen half, and $\Delta y$ is the same for the vertical position.

\textit{Jedi-3B: input resolution.}\enspace Jedi-3B's errors have no consistent direction: its right-half errors do not grow, and its left-half errors shift slightly right. We attribute its failure to input resolution: Jedi caps its input near 1080p, so 4K screenshots arrive already downscaled and contain little redundancy, and on ScreenSpot-Pro \pepite{} selects no better than random.

\textit{Holo-3.1-9B: a token-counting hypothesis.}\enspace Holo-3.1-9B's clicks shift left, by 21\% of screen width for right-half targets, with under 1\% vertical error; its base model, Qwen3.5-9B, behaves the same way (Table~\ref{tab:direction}; Appendix~\ref{app:additional}). We hypothesize that the 9B computes $x$ partly by counting the kept tokens to the target's left instead of reading their positions. If so, removing tokens right of the target should not move the click, while removing them left of it should. We remove 25\% of each image's tokens only left of the target, only right of it, or anywhere (Table~\ref{tab:directed} in Appendix~\ref{app:mechanism}). Left-only removal drops Holo-3.1-9B from 93.3 to 33.2 on ScreenSpot-v2 and shifts its clicks 10.8\% of the width to the left; right-only removal leaves it at 92.6 with no shift. Holo-3.1-4B loses accuracy under left-only removal, but its clicks do not move. The 9B shifts about a third as far as counting alone predicts, so it appears to use both the positions and the count.

\paragraph{Mechanistic support.}
Two observations on the Qwen3.5 base models suggest that the score removes tokens the model itself treats as unimportant. Most Qwen3.5 layers are gated-DeltaNet layers \citep{yang2025gdn}, which add each token to a fixed-size memory, weighted by a write gate $\beta_t$. Across image tokens, $\beta_t$ falls as the redundancy score rises (Spearman $-0.74$ for the 4B and $-0.71$ for the 9B, first recurrent layer), so the tokens \pepite{} removes are those these layers already store weakly. Pruning also does not reduce the share of attention from the answer position to the target's tokens (9B median: $0.006 \to 0.008$ over 105 items). Both results are correlations and do not show that the model ignores the removed tokens (Figure~\ref{fig:overlay}, Appendix~\ref{app:mechanism}).

\section{Related work}
\label{sec:related}

\paragraph{Efficient GUI agents.}
Three concurrent preprints reduce screenshot tokens for GUI agents. FocusUI \citep{ouyang2026focusui} trains an instruction-conditioned scorer, so its selection is recomputed for every instruction, and replaces each run of dropped tokens with a placeholder to keep positions continuous. AQuaUI \citep{li2026aquaui} builds an adaptive quadtree over the screenshot and merges each leaf into one token, keeping the retained tokens' spatial positions. PixelPrune \citep{wang2026pixelprune} removes predictable patches by pixel-level predictive coding before the vision encoder, which also saves encoder compute. Like AQuaUI and PixelPrune, \pepite{} is training-free and ignores the instruction; it scores the encoder's output instead of pixels and drops tokens without merging them. Other work compresses multi-step histories \citep{chen2025simpagent,xu2026guipruner,li2026wherehow,abaskohi2026revision} or the KV cache \citep{wan2024lookm}.

\paragraph{Image token pruning and merging.}
Attention-based methods rank tokens inside the language model \citep{chen2024fastv,zhang2025sparsevlm}; encoder-side criteria, like ours, score tokens before the language model runs \citep{yang2025visionzip}; DivPrune \citep{alvar2025divprune} selects for embedding diversity. Merging \citep{bolya2023tome,shang2025prumerge} and learned compressors \citep{li2023blip2,alayrac2022flamingo,cai2025matryoshka} discard spatial identity. \citet{liao2026rightbenchmark} show that downscaling matches or beats many token-reduction methods on general VQA; we adopt it as a baseline (\S\ref{sec:results}). Pruning can also damage spatial information: attention-based criteria are biased toward removing the top of the image \citep{endo2025feather}, pruning disrupts the model's spatial reference frame \citep{huang2026nuwa}, and some RoPE positions act as implicit coordinates \citep{sun2026ivcprune}.

\section{Conclusion}
\label{sec:conclusion}

\pepite{} prunes image tokens without training, scores the image without the instruction, and leaves each remaining token at its original 2D position. At $\rho{=}0.5$, five of seven grounding models lose a median of 1.2 points on ScreenSpot-v2 and 3.0 on ScreenSpot-Pro, and in a simulated agent workload serving throughput rises by a mean of 29\% without vLLM's embedding cache and 44\% with it. Three results apply beyond \pepite: the original positions are necessary (compacting the columns drops Holo-3.1-4B from 92.6 to 39.2); the selection rule affects accuracy (redundancy beats random selection in 13 of 14 comparisons, and diversity selection does worse than random in three of four); and tolerance depends on the model (Jedi-3B's inputs arrive already downscaled, and Holo-3.1-9B appears to partly count tokens). We release the vLLM implementation and the experiment code; Appendix~\ref{app:limitations} discusses limitations.

\bibliographystyle{plainnat}
\bibliography{references}

\newpage
\appendix

\section{Mechanism analysis of the Qwen3.5-9B failure}
\label{app:mechanism}

The main text hypothesizes that the failure of Qwen3.5-9B (and of Holo-3.1-9B, post-trained from it) lies in the assembly of the output coordinate rather than in retrieval of the target. This appendix gives the observations behind this hypothesis and an intervention that tests it. Unless stated otherwise, the observational experiments use Qwen3.5-9B and Qwen3.5-4B (the failing model and its closest tolerant relative) on ScreenSpot-v2 at $\rho{=}0.5$, with coordinates expressed as fractions of screen width; the intervention uses the Holo-3.1 models.

\paragraph{Error pattern.}
Clicks displace leftward while the vertical coordinate is largely unaffected (Table~\ref{tab:direction}), and the damage grows with the target's horizontal position: pruning turns 20\% of targets in the left third of the screen into misses, 64\% in the middle third, and 70\% in the right third. The errors are bimodal rather than uniformly noisy: one subset of clicks stays nearly exact, and the failing subset displaces far leftward.

\paragraph{A global rescale does not recover accuracy.}
If pruning compressed the model's coordinate scale uniformly, dividing predictions by the fitted slope would repair it. It does not: rescaling lowers Qwen3.5-9B from 48.6\% to 39.2\% on a 100-item probe set (Holo-3.1-9B: 44\% to 40\%), because it displaces the exact clicks without repairing the failed ones. Together with the bimodal errors, this rules out a uniform compression of predicted $x$.

\paragraph{Counting correlates with the displacement.}
For each pruned image we compute the fraction of tokens to the target's left that pruning removed, which is the displacement a model would show if it derived $x$ from the count of kept tokens to the target's left instead of from their positions. This mask-predicted displacement correlates with the observed click displacement ($r \approx 0.55$). On identical images and identical pruning masks, Qwen3.5-9B expresses about 63\% of the predicted counting error and Qwen3.5-4B about 20\%.

\paragraph{Attention mass on the target is preserved.}
Both models run on identical inputs and masks ($n{=}105$, targets across the screen). At the end of prefill, pruning does not reduce the attention the answer position places on the target's tokens (median at the last probed layer: $0.010 \to 0.012$ for the 4B, $0.006 \to 0.008$ for the 9B), and the shift of the attention centroid is uncorrelated with the click error ($r = -0.08$/$-0.13$). Because attention is renormalized after pruning, preserved mass does not show that the model uses this evidence, but the 9B's displaced clicks do not come from attending elsewhere.

\paragraph{Position information remains decodable.}
A probe trained to read each image token's column from the hidden states continues to track the \emph{true} column under pruning, and the partial correlations show the count of kept tokens adds almost nothing beyond it (Table~\ref{tab:probe}). The position information the method preserves is thus still present and readable in the hidden states of both models.

\begin{table}[h!]
  \caption{Column probe under pruning: correlation with the true column ($r$), and partial correlations given the counted column ($r_{\text{true}|\text{cnt}}$) and the reverse ($r_{\text{cnt}|\text{true}}$).}
  \label{tab:probe}
  \centering
  \small
  \begin{tabular}{lrrrrrr}
    \toprule
    & \multicolumn{3}{c}{Qwen3.5-4B} & \multicolumn{3}{c}{Qwen3.5-9B} \\
    \cmidrule(lr){2-4} \cmidrule(lr){5-7}
    Layer & $r$ & $r_{\text{true}|\text{cnt}}$ & $r_{\text{cnt}|\text{true}}$ & $r$ & $r_{\text{true}|\text{cnt}}$ & $r_{\text{cnt}|\text{true}}$ \\
    \midrule
    2  & 0.61 & 0.43 & $-0.03$ & 0.50 & 0.36 & $-0.05$ \\
    16 & 0.71 & 0.44 & $0.13$  & 0.50 & 0.28 & $0.06$  \\
    28 & 0.53 & 0.42 & $-0.11$ & 0.37 & 0.27 & $-0.05$ \\
    \bottomrule
  \end{tabular}
\end{table}

\begin{figure}[h!]
  \centering
  \includegraphics[width=0.624\linewidth]{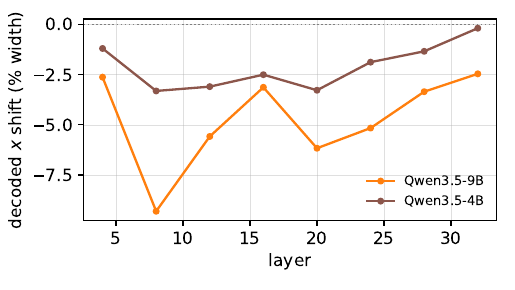}
  \caption{At each layer, we train a linear probe on the unpruned run to predict the target's $x$ from the final prompt token's hidden state ($n{=}300$; 180 train / 120 test; last-layer $R^2$: 0.52/0.48 for 9B/4B), then apply the same probe to the pruned run of the same items. The curves show the mean change of its prediction, in \% of screen width; negative is leftward. Both models drift left in mid-stack; from layer 20 the 4B's late layers remove 94\% of the drift ($-3.3\% \to -0.2\%$) and the 9B's remove 60\% ($-6.2\% \to -2.5\%$).}
  \label{fig:probe}
\end{figure}

\paragraph{The displacement appears where the answer is assembled.}
A second probe, trained on the final prompt token to predict the target's $x$, localizes the failure (Figure~\ref{fig:probe}): both models drift left mid-stack, the 4B's late layers correct the drift, and the 9B's correct it only partially, leaving a final displacement of $-2.5\%$ versus the 4B's $-0.2\%$. This is consistent with a difference in the late-layer mapping from attended evidence to the output coordinate rather than an encoding defect.

\begin{figure}[h!]
  \centering
  \makebox[\linewidth][c]{\includegraphics[width=1.05\linewidth]{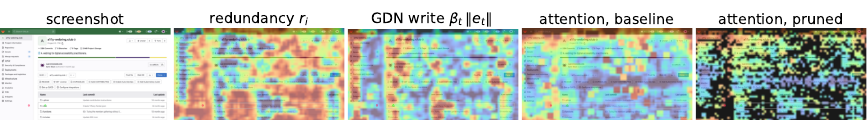}}
  \caption{Qwen3.5-9B, one ScreenSpot-v2 item. Panels: screenshot, redundancy score, gated DeltaNet's write magnitude $\beta_t\|e_t\|$, and attention from the answer position before and after pruning (black cells are the pruned tokens). More examples in Figure~\ref{fig:overlays}.}
  \label{fig:overlay}
\end{figure}

\begin{figure}[p]
  \centering
  \begin{subfigure}{\linewidth}
    \includegraphics[width=\linewidth]{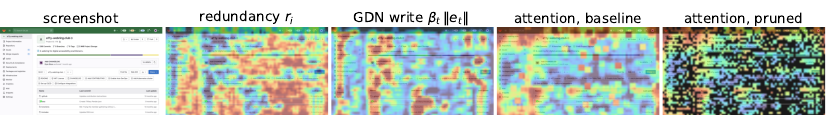}
    \caption{Qwen3.5-4B, web/007 (the Figure~\ref{fig:overlay} item)}
  \end{subfigure}
  \begin{subfigure}{\linewidth}
    \includegraphics[width=\linewidth]{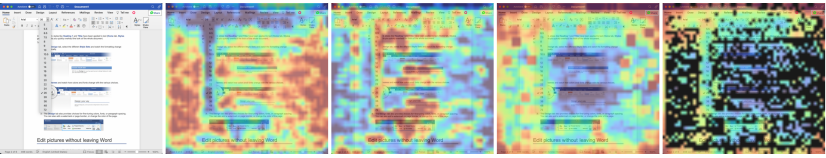}
    \caption{Qwen3.5-4B, desktop/020}
  \end{subfigure}
  \begin{subfigure}{\linewidth}
    \includegraphics[width=\linewidth]{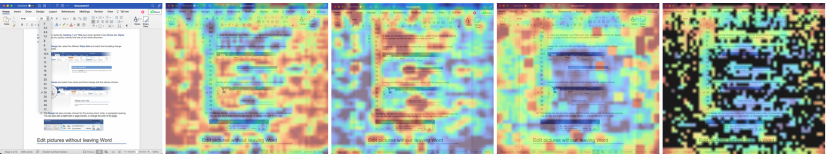}
    \caption{Qwen3.5-9B, desktop/020}
  \end{subfigure}
  \begin{subfigure}{\linewidth}
    \includegraphics[width=\linewidth]{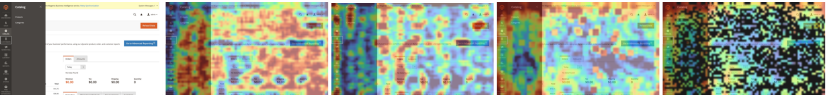}
    \caption{Qwen3.5-4B, web/008}
  \end{subfigure}
  \begin{subfigure}{\linewidth}
    \includegraphics[width=\linewidth]{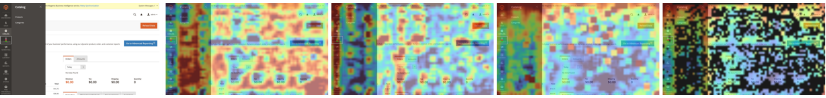}
    \caption{Qwen3.5-9B, web/008}
  \end{subfigure}
  \begin{subfigure}{\linewidth}
    \includegraphics[width=\linewidth]{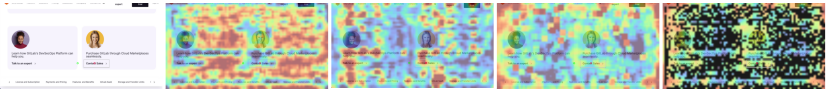}
    \caption{Qwen3.5-4B, web/017}
  \end{subfigure}
  \begin{subfigure}{\linewidth}
    \includegraphics[width=\linewidth]{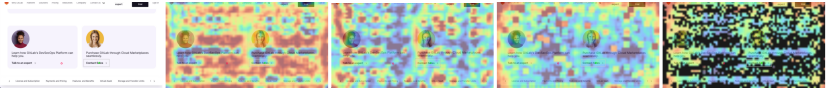}
    \caption{Qwen3.5-9B, web/017}
  \end{subfigure}
  \caption{Overlays for randomly selected ScreenSpot-v2 items, both models on identical inputs and pruning masks. Panels as in Figure~\ref{fig:overlay}: screenshot, redundancy score, gated-DeltaNet write magnitude, and answer-position attention before and after pruning (black cells are the pruned tokens).}
  \label{fig:overlays}
\end{figure}

\paragraph{The redundancy score aligns with the model's own gating.}
In the gated-DeltaNet layers \citep{yang2025gdn}, the write gate $\beta_t$ anticorrelates with our redundancy score (Spearman $-0.74$ / $-0.71$ for 4B/9B at the first recurrent layer): the tokens we prune are the tokens the model already writes weakly into its recurrent state. The decay gate is near-constant across tokens (coefficient of variation $\approx 0.01$), so only $\beta_t$ varies across tokens. Figures~\ref{fig:overlay} and~\ref{fig:overlays} overlay the score, the write magnitude, and the attention on randomly selected items.

\paragraph{Target-region survival does not separate hits from misses.}
Pruning keeps tokens inside the target's bounding box at rate 0.73 versus 0.50 overall, at the same rate for correct and incorrect answers; local evidence loss at the target does not explain which clicks fail.

\paragraph{Hypothesis.}
We hypothesize that the failing models compute the output $x$ partly by counting the image tokens to the target's left instead of reading the positions of the kept tokens. The hybrid architecture allows this: positions enter only the full-attention layers, through M-RoPE, while the gated-DeltaNet layers, most of the stack, process tokens in order without positions and can carry counts but not coordinates. On unpruned inputs the two computations agree, so training cannot distinguish them; pruning separates them, and only models that read positions keep their accuracy. The hypothesis predicts what we observe: a leftward shift that grows with the number of removed tokens left of the target, larger in the right half of the screen, with the vertical coordinate intact. The directed-pruning test (\S\ref{sec:results}) supports it.

\paragraph{Directed-pruning protocol.}
We remove 25\% of each image's tokens, chosen by redundancy score, strictly left of the target, strictly right of it, or anywhere at the same budget; the target box plus a one-token margin is never removed. Table~\ref{tab:directed} reports the results. We keep only items where both sides have enough candidate tokens, mostly targets away from the screen edges, so all conditions and the unpruned baseline run on the same items (ScreenSpot-v2 $n{=}283$, ScreenSpot-Pro $n{=}738$). On ScreenSpot-Pro, right-only removal also costs Holo-3.1-9B 15 points, but without a shift. Counting alone would predict a shift of $-30.5\%$ for left-only removal on ScreenSpot-v2, three times the observed $-10.8\%$. These runs use our Hugging Face transformers implementation (Appendix~\ref{app:impl}).

\begin{table}[h!]
  \caption{Directed pruning on Holo-3.1: accuracy (\%) and horizontal click shift $\Delta x$ (\% of screen width).}
  \label{tab:directed}
  \centering
  \footnotesize
  \setlength{\tabcolsep}{4pt}
  \begin{tabular}{llrrrrrrr}
    \toprule
    & & unpruned & \multicolumn{2}{c}{left of target} & \multicolumn{2}{c}{anywhere} & \multicolumn{2}{c}{right of target} \\
    \cmidrule(lr){4-5} \cmidrule(lr){6-7} \cmidrule(lr){8-9}
    Model & Benchmark ($n$) & acc. & acc. & $\Delta x$ & acc. & $\Delta x$ & acc. & $\Delta x$ \\
    \midrule
    Holo-3.1-4B & ScreenSpot-v2 (283)  & 91.5 & 79.5 & $-0.4$  & 91.5 & $-0.1$ & 92.6 & $-0.2$ \\
                & ScreenSpot-Pro (738) & 71.5 & 58.8 & $+0.6$  & 72.4 & $+0.1$ & 68.8 & $-0.2$ \\
    Holo-3.1-9B & ScreenSpot-v2 (283)  & 93.3 & 33.2 & $-10.8$ & 84.1 & $-0.9$ & 92.6 & $+0.5$ \\
                & ScreenSpot-Pro (738) & 73.2 & 7.7  & $-11.8$ & 42.8 & $-1.7$ & 58.3 & $-0.4$ \\
    \bottomrule
  \end{tabular}
\end{table}

\begin{figure}[h!]
  \centering
  \includegraphics[width=\linewidth]{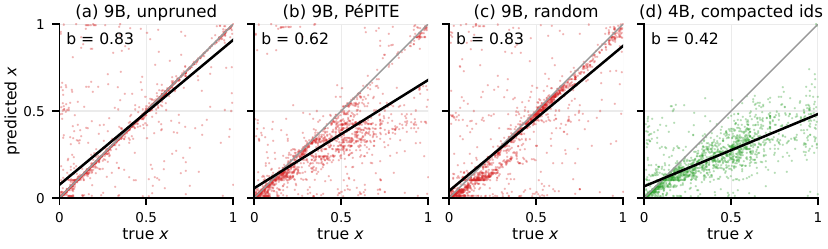}
  \caption{Predicted versus true horizontal click position on ScreenSpot-Pro, with least-squares slope $b$.}
  \label{fig:drift}
\end{figure}

\paragraph{Slope diagnostic.}
For each model, pruned and unpruned, we fit $\hat{x} = a + b\,x$ by ordinary least squares over all items (fractional coordinates; ground truth is the bounding-box center) and report $\Delta b = b_{\text{pruned}} - b_{\text{base}}$. Holo-3.1-9B shows large negative shifts ($-0.12$ on ScreenSpot-v2, $-0.21$ on ScreenSpot-Pro). The six other models stay within $|\Delta b| \le 0.035$; Jedi-3B, which loses 16.0 points on ScreenSpot-Pro through its input resolution, reaches $-0.035$ there, a sixth of the 9B's shift, so the diagnostic separates the positional failure from resolution damage. It does not detect failures earlier than accuracy: in a power analysis (1000 subsamples per size), a paired McNemar test is at least as powerful at every pruning ratio ($\rho{=}0.3$, $n{=}25$: power 0.75 versus 0.22), and testing $H_0: b{=}1$ rejects tolerant models at large $n$, whose ScreenSpot-v2 slopes are 0.87--0.97 even when pruned. Accuracy is therefore the quantity to test robustness with: on 100 ScreenSpot-v2 items, a McNemar test detects the failing model's drop at $p < 10^{-10}$, so about 100 labeled items suffice to check a model's tolerance. $\Delta b$ only identifies the failure mode. On ScreenSpot-Pro (Figure~\ref{fig:drift}), \pepite{} lowers Holo-3.1-9B's slope from 0.83 to 0.62, random pruning leaves it at 0.83, and compacted columns lower Holo-3.1-4B's to 0.42.

\FloatBarrier
\section{Additional results}
\label{app:additional}

\paragraph{Base models.}
The base models are not competitive GUI grounders; we evaluate them for attribution (Table~\ref{tab:base}). Qwen3.5-9B, the base model of Holo-3.1-9B, degrades under pruning the same way, so the failure originates in pre-training rather than in the grounding fine-tune; the 0.8B--4B models of the same family tolerate pruning. Neither scale nor architecture predicts tolerance: the smaller models and Holo-3.1-4B share the 9B's hybrid architecture, so tolerance has to be measured per model. The models vary in output-format compliance (parse rates 82--96\% on ScreenSpot-v2, 66--94\% on ScreenSpot-Pro; unparsable outputs count as misses), which contributes to the non-monotone ordering across scales.

\begin{table}[h!]
  \caption{Accuracy (\%) of the Qwen3.5 base models, $\rho{=}0.5$.}
  \label{tab:base}
  \centering
  \scriptsize
  \setlength{\tabcolsep}{3pt}
  \begin{tabular}{lrrrrrr}
    \toprule
    & \multicolumn{3}{c}{ScreenSpot-v2} & \multicolumn{3}{c}{ScreenSpot-Pro} \\
    \cmidrule(lr){2-4} \cmidrule(lr){5-7}
    Model & unpruned & \pepite & random & unpruned & \pepite & random \\
    \midrule
    Qwen3.5-0.8B & 72.3 & 67.2 & 45.3 & 28.0 & 24.8 & 9.2 \\
    Qwen3.5-2B   & 60.0 & 59.6 & 46.9 & 14.7 & 16.1 & 7.8 \\
    Qwen3.5-4B   & 69.5 & 61.5 & 48.2 & 19.9 & 17.8 & 7.1 \\
    Qwen3.5-9B   & 80.9 & 47.2 & 30.4 & 30.3 &  8.3 & 3.5 \\
    \bottomrule
  \end{tabular}
\end{table}

\paragraph{Renumbering details.}
\emph{1-D} gives the whole sequence one running index on all three M-RoPE channels, as for text; \emph{compacted columns} keeps the $t$ and $h$ of each kept token and renumbers $w$ within each row so that the row's tokens take consecutive columns, starting from the image's leftmost kept column. On ScreenSpot-v2, under 1-D positions without pruning, Holo-3.1-4B's clicks move in both directions ($+5.5\%$ of the width for left-half targets, $-4.1\%$ for right-half targets) and its vertical error grows ($+2.2\%$), as expected once the layout is lost. Under compacted columns they move only left ($-7.4\%$ and $-25.7\%$; slope $0.97 \to 0.62$) with no vertical error ($-0.3\%$). For Holo-3.1-9B, compaction lowers the slope from 0.84 (original positions) to 0.68. These runs use our Hugging Face transformers implementation (Appendix~\ref{app:impl}).

\paragraph{DivPrune.}
DivPrune \citep{alvar2025divprune} keeps the most mutually different tokens: it starts from the token whose nearest neighbor is farthest and repeatedly adds the token farthest from those already kept. We re-implemented it from its reference code with the same budget and original positions. It scores below random selection in three of four comparisons (Table~\ref{tab:selection}). Screenshots contain many near-identical tokens that all matter, such as lines of text and rows of icons; a diversity criterion keeps one representative per cluster and discards the rest, while a redundancy score removes flat background first. Table~\ref{tab:selection} comes from our Hugging Face transformers implementation (Appendix~\ref{app:impl}), so it differs slightly from Table~\ref{tab:main}.

\paragraph{Jedi-3B and input resolution.}
Jedi-3B resizes its inputs to roughly 1080p, which is consistent with its behavior across our baselines (Table~\ref{tab:main}). Downscaling costs it nothing (ScreenSpot-v2: $88.8 \to 89.1$; ScreenSpot-Pro: $36.3 \to 36.7$), because its pipeline performs a similar resize anyway: on ScreenSpot-Pro its downscaled inputs keep $1.9\times$ \pepite's tokens on average and equal the unpruned input for 60\% of items (Appendix~\ref{app:impl}). Cosine pruning costs it more than any model except Holo-3.1-9B ($-6.4$ on ScreenSpot-v2, $-16.0$ on ScreenSpot-Pro), and on ScreenSpot-Pro cosine and random selection score alike (20.3 vs.\ 21.8): the downscaled grid retains little redundancy, so the score separates tokens poorly. Its slope barely changes ($\Delta b = -0.035$ on ScreenSpot-Pro against $-0.21$ for Holo-3.1-9B; Appendix~\ref{app:mechanism}), so the damage looks like lost detail with a slight pull toward the screen center rather than a leftward drift, although small mean errors cannot exclude errors that cancel.

\FloatBarrier
\section{Implementation details}
\label{app:impl}

\paragraph{Hardware.}
All accuracy evaluations and serving benchmarks run on a single H100 GPU with tensor parallelism 1.

\paragraph{vLLM integration.}
The released implementation adds image pruning to vLLM's Qwen3-VL (including Qwen3.5), Qwen2.5-VL and GLM-4.1V model families, alongside its video-pruning machinery \citep{bagrov2025evs}. The score of Eq.~\ref{eq:score} is computed once per image on the vision-encoder output; since $r_i = (\hat{e}_i^\top \sum_j \hat{e}_j - 1)/(N-1)$ for unit-normalized $\hat{e}$, it needs no $N \times N$ similarity matrix. The multimodal processor emits one placeholder per kept token, so the pruned tokens never enter the language model. Each kept token's grid coordinates are stored in two extra channels of its embedding and cached with it; at prefill, the model runner writes the M-RoPE positions from them, and the text after the image keeps its unpruned positions. The cache key of a pruned image includes the pruning settings, and a re-encoded image reuses its first selection, so cached embeddings and KV blocks stay consistent. Tests check the score against the pairwise definition, the positions against the unpruned computation, that $\rho{=}0$ reproduces unpruned outputs exactly, and that pruned prefill does not depend on chunk boundaries. Pruning runs in both of vLLM's model runners; at $\rho{=}0.5$, its ScreenSpot-v2 accuracy (Holo-3.1-4B 92.5 on both, Holo-3.1-9B 57.7) matches our Hugging Face implementation (92.6 and 57.8).

\paragraph{Evaluation protocol.}
Our copy of ScreenSpot-v2 has $n{=}1271$ of its 1272 items, and ScreenSpot-Pro $n{=}1581$. All evaluations use greedy decoding; the output budget is 512 tokens for the grounding models, except GLM-4.1V-9B (1024), which we prompt for a bounding box, following its native convention, and score by the box center; the base models run at 2048, since their long reasoning outputs truncate at smaller budgets. Prompts follow each model's grounding protocol: H Company's evaluation prompts for the Holo-3.1 models, UI-TARS-1.5 and UI-Venus, OSWorld-G's ScreenSpot script for Jedi-3B, the GUI-Owl authors' grounding prompt, and GLM-V's bounding-box prompt. Scoring parses each model's native output convention (absolute-pixel or normalized coordinates) and maps predictions back to original image pixels where a model resizes its input (e.g.\ Jedi's smart resize). A click inside the target bounding box counts as correct; unparsable outputs count as misses.

\paragraph{Serving benchmark.}
Each run issues 256 grounding requests carrying $k \in \{1, 2, 3\}$ screenshots drawn from ScreenSpot-v2, each copy made unique by $\pm 2$ pixel noise, so no cache can reuse work across requests; prefix caching is off and the multimodal-processor cache never hits. Outputs are fixed at 128 tokens (\texttt{ignore\_eos}) at temperature 0. Both conditions run on the same vLLM build (a 0.30 development build) and model runner (V1), each server alone on one GPU with the model's default image-processor settings. After each boot, one untimed pass warms the server and five timed passes run at concurrency 64; each condition is booted twice on the same requests, and Table~\ref{tab:serving} and Figure~\ref{fig:throughput} report the mean of the ten timed passes. Single passes are noisy: over 15 timed passes and three boots of the unpruned Holo-3.1-4B at $k{=}1$ (vLLM 0.29), throughput varied with a coefficient of variation of 4.7\% (7.37--8.77 requests/s), two passes differed by 5.0\% in the median case, and 10\% of pairs differed by more than 10.9\%. In Table~\ref{tab:serving}, the pass-to-pass standard deviation is at most 4\% of the mean, and the two boots' gains agree within 3 points for every model and $k$. On Model Runner V2, vLLM's default, the unpruned servers are within 2\% of V1 for both Holo-3.1 models and every $k$, so pinning V1 does not slow the baseline.

\paragraph{Agent workload.}
A synthetic replay runs 64 trajectories concurrently, each a closed loop of 12 steps. Step $t$ carries the screenshots of steps $t{-}2$ to $t$; older screenshots are replaced by a text placeholder, and each past step keeps a short synthetic action as its assistant turn, so both conditions process identical text. Screenshots are unique ScreenSpot-v2 copies reused byte for byte while in the window, and outputs are 128 tokens. The server runs Model Runner V2 with prefix caching and the multimodal-processor cache on, as in production, with or without vLLM's CPU embedding cache (\texttt{ECCPUConnector}, 8\,GB), which stores encoder outputs (here the pruned embeddings with their positions) and reloads them when a screenshot recurs. Without it, only vLLM's GPU encoder cache can reuse an embedding, and it holds about six unpruned screenshots. We time three passes of 768 steps after a warm-up pass, with two boots per condition that agree within 3.1\% (Table~\ref{tab:agent}). Without the embedding cache, \pepite{} gains 19--33\% and cuts the prompt from 7{,}776 to 4{,}086 tokens per step for Holo-3.1. With it, \pepite{} gains 33--50\%: once recurring screenshots skip the vision encoder, the prefill that \pepite{} halves is a larger share of each step. For both Holo-3.1 models, the two together reach 1.9$\times$ the uncached throughput, more than the product of their separate gains (1.70--1.76$\times$); since the cache never evicts an entry still in use, the additional gain does not come from cache capacity. The processor cache serves 63.6\% of screenshot occurrences, every recurrence in the window; the prefix cache serves about 5\% of prompt tokens, since the oldest screenshot changes at every step. Pruned embeddings served from the embedding cache on a second pass give the same ScreenSpot-v2 accuracy as freshly encoded ones (92.3 vs.\ 92.2 for Holo-3.1-4B), and per-item clicks differ less between the two passes than between two fresh servers.

\begin{table}[h]
  \caption{Simulated agent workload, steps per second.}
  \label{tab:agent}
  \centering
  \small
  \setlength{\tabcolsep}{4pt}
  \begin{tabular}{lrrrrrrr}
    \toprule
    & \multicolumn{3}{c}{no embedding cache} & \multicolumn{3}{c}{embedding cache} & \\
    \cmidrule(lr){2-4} \cmidrule(lr){5-7}
    Model & unpruned & \pepite & gain & unpruned & \pepite & gain & both \\
    \midrule
    Holo-3.1-4B    & 3.63 & 4.63 & +27\% & 5.00 & 6.92 & +38\% & +91\% \\
    Holo-3.1-9B    & 2.63 & 3.33 & +27\% & 3.53 & 5.00 & +42\% & +90\% \\
    UI-Venus-7B    & 2.07 & 2.68 & +30\% & 2.85 & 4.17 & +47\% & +102\% \\
    GUI-Owl-7B     & 2.17 & 2.89 & +33\% & 2.90 & 4.37 & +50\% & +101\% \\
    Jedi-3B        & 3.85 & 4.58 & +19\% & 5.90 & 7.85 & +33\% & +104\% \\
    UI-TARS-1.5-7B & 2.05 & 2.68 & +31\% & 2.81 & 4.16 & +48\% & +103\% \\
    GLM-4.1V-9B    & 1.57 & 2.10 & +33\% & 2.20 & 3.29 & +49\% & +109\% \\
    \bottomrule
  \end{tabular}
\end{table}

\paragraph{Downscaling token budgets.}
We measured the image tokens the language model receives under each condition, from the servers' prompt-token counts in the runs of Table~\ref{tab:main}. Downscaling by $1/\sqrt{2}$ matches \pepite's budget for the Holo-3.1 models, GUI-Owl-7B and UI-TARS-1.5-7B (ratio of tokens 1.00--1.05 on both benchmarks). It keeps more tokens elsewhere: Jedi-3B's processor caps screenshots near 1080p, so once a screenshot has twice the cap's pixels the downscaled image hits the cap too ($1.49\times$ \pepite's tokens on ScreenSpot-v2, $1.89\times$ on ScreenSpot-Pro); UI-Venus-7B's client resize enlarges screenshots below 2 megapixels ($1.37\times$ and $1.38\times$); and GLM-4.1V-9B's cap absorbs part of it on ScreenSpot-Pro ($1.33\times$). These comparisons therefore favor downscaling.

\paragraph{Hugging Face implementation.}
The directed-pruning, token-position (including the compacted-columns row of Table~\ref{tab:direction}), DivPrune and probing experiments need pruning modes the vLLM integration does not offer, so they run in Hugging Face transformers: the same cosine score on the vision-encoder output, the kept tokens' M-RoPE positions taken from the full-sequence position computation and subset to the kept tokens, and greedy decoding that uses the sparse positions. On every condition of Table~\ref{tab:main}, it matches the vLLM integration within 0.7 points for both Holo-3.1 models. Table~\ref{tab:direction}'s Qwen3.5-9B row and the base-model results (Table~\ref{tab:base}, Appendix~\ref{app:mechanism}) come from an earlier version of our implementation.

\begin{table}[t]
  \caption{Serving throughput (requests per second) with $k$ screenshots per request.}
  \label{tab:serving}
  \centering
  \small
  \begin{tabular}{lrrrrrr}
    \toprule
    & \multicolumn{2}{c}{$k{=}1$} & \multicolumn{2}{c}{$k{=}2$} & \multicolumn{2}{c}{$k{=}3$} \\
    \cmidrule(lr){2-3} \cmidrule(lr){4-5} \cmidrule(lr){6-7}
    Model & unpruned & \pepite & unpruned & \pepite & unpruned & \pepite \\
    \midrule
    Holo-3.1-4B    & 9.39 & 11.53 & 5.20 & 6.65 & 3.56 & 4.58 \\
    UI-Venus-7B    & 5.22 & 6.78 & 2.68 & 3.59 & 1.78 & 2.43 \\
    GUI-Owl-7B     & 5.51 & 7.32 & 2.83 & 3.89 & 1.87 & 2.64 \\
    Jedi-3B        & 10.17 & 12.11 & 5.36 & 6.41 & 3.62 & 4.40 \\
    UI-TARS-1.5-7B & 5.21 & 6.77 & 2.67 & 3.59 & 1.77 & 2.43 \\
    GLM-4.1V-9B    & 4.05 & 5.26 & 2.07 & 2.78 & 1.35 & 1.87 \\
    Holo-3.1-9B    & 6.38 & 8.09 & 3.47 & 4.55 & 2.38 & 3.16 \\
    \bottomrule
  \end{tabular}
\end{table}

\FloatBarrier
\section{Limitations}
\label{app:limitations}
Our agent workload is simulated, and its embedding cache holds every screenshot still in use, so the capacity benefit of pruned entries (twice the images per byte at $\rho{=}0.5$) remains arithmetic. The directed-pruning, renumbering and DivPrune experiments cover only the two Holo-3.1 models, and the base-model and probing analyses (Appendix~\ref{app:mechanism}) use a few hundred items and are observational.

\end{document}